\documentclass[10pt,letterpaper]{article}
\usepackage[OT1]{fontenc}
\usepackage{iftex}
\ifPDFTeX\pdfminorversion=7\relax\fi
\usepackage[utf8]{inputenc}
\usepackage{tgadventor}
\usepackage[letterpaper,left=25mm,right=25mm,top=25mm,bottom=25mm,
  headheight=21pt,headsep=14pt,footskip=24pt]{geometry}
\usepackage[dvipsnames]{xcolor}
\usepackage{graphicx,booktabs,colortbl,array,tabularx}
\newcolumntype{Y}{>{\centering\arraybackslash}X}
\usepackage{amsmath,amssymb}
\usepackage{fix-cm,placeins,needspace}
\usepackage[numbers,sort&compress]{natbib}
\usepackage{microtype,xspace,etoolbox}
\usepackage[hyphens]{url}
\usepackage{titlesec,tocloft,fancyhdr}
\usepackage[most]{tcolorbox}
\usepackage[font=small,labelfont=bf,labelsep=period]{caption}
\usepackage{subcaption}
\usepackage{enumitem}

\definecolor{pkured}{rgb}{0.62352941,0.00000000,0.08074482}
\definecolor{pkupale}{rgb}{1.00000000,0.94117647,0.94879391}
\definecolor{pkubrand}{RGB}{139,0,18}
\usepackage[breaklinks,colorlinks,allcolors=pkured,hyperfootnotes=false,
  bookmarksnumbered,pdfencoding=auto]{hyperref}
\usepackage[capitalize]{cleveref}

\setlist[itemize]{leftmargin=*,topsep=3pt,itemsep=2pt}
\titleformat{\section}{\sffamily\bfseries\large\color{pkured}}{\thesection}{0.9em}{}
\titleformat{\subsection}{\sffamily\bfseries\normalsize\color{pkured}}{\thesubsection}{0.8em}{}
\titlespacing*{\section}{0pt}{14pt plus 3pt minus 2pt}{7pt}
\titlespacing*{\subsection}{0pt}{10pt plus 2pt minus 1pt}{5pt}
\renewcommand{\paragraph}[1]{\par\addvspace{5pt}\noindent\textbf{#1}\enspace}

\renewcommand{\headrulewidth}{0.4pt}
\renewcommand{\headrule}{\hbox to\headwidth{\color{pkured}\leaders\hrule height \headrulewidth\hfill}}
\fancypagestyle{plain}{\fancyhf{}\fancyfoot[C]{\thepage}\renewcommand{\headrulewidth}{0pt}}

\renewenvironment{abstract}{\par\normalfont\normalsize\ignorespaces}{\par}

\makeatletter
\DeclareRobustCommand\onedot{\futurelet\@let@token\@onedot}
\def\@onedot{\ifx\@let@token.\else.\null\fi\xspace}

\makeatother

\hypersetup{
  pdftitle={Hybrid3D-RL: Hybrid-Space Reinforcement Learning for High-Fidelity 3D Generation},
  pdfauthor={Jiaye Fu, Youtian Lin, Shuang Wu, Jiachen Qian, Siwei Ma, Feihu Zhang, Jiaqi Zhang, Yao Yao}
}
\newcommand{\reportdate}{December 8, 2026}
\begin{document}
\vspace*{-9mm}
\noindent\makebox[\linewidth][c]{%
  \begin{minipage}{\dimexpr\textwidth+10mm\relax}
    \thispagestyle{empty}
\begingroup
\setlength{\parskip}{2pt}
\vspace*{-8pt}
\noindent
\begin{minipage}[b]{0.68\textwidth}
  \includegraphics[height=24pt]{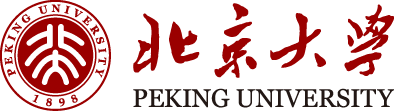}\hspace{18pt}%
  \includegraphics[height=24pt]{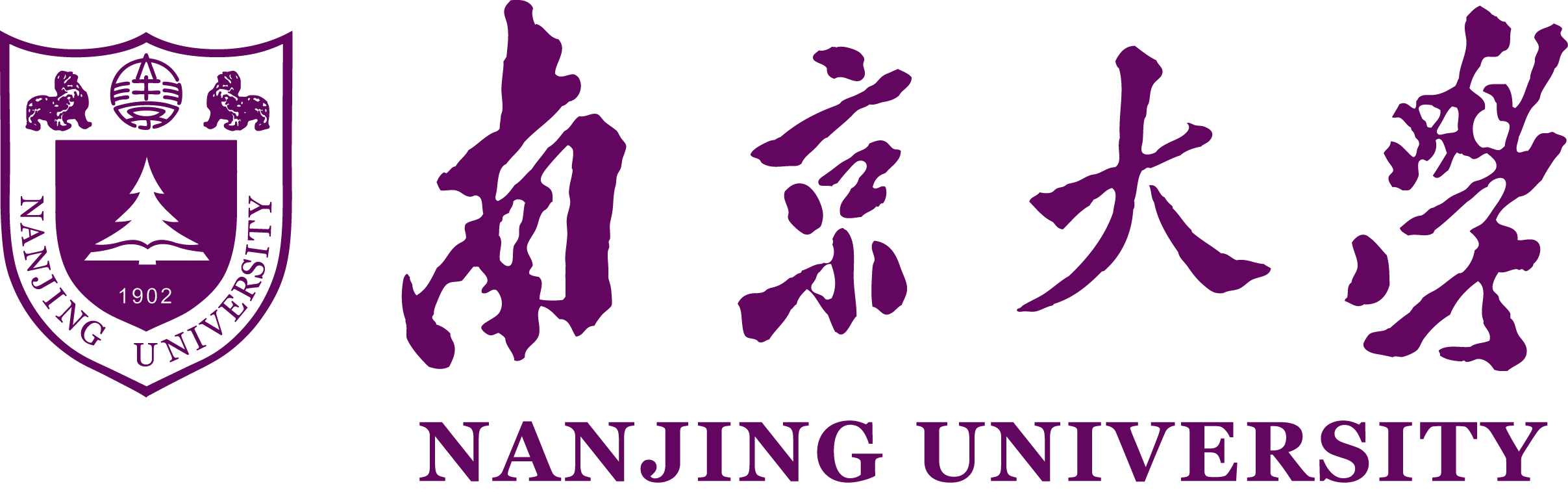}\hspace{18pt}%
  \includegraphics[height=24pt]{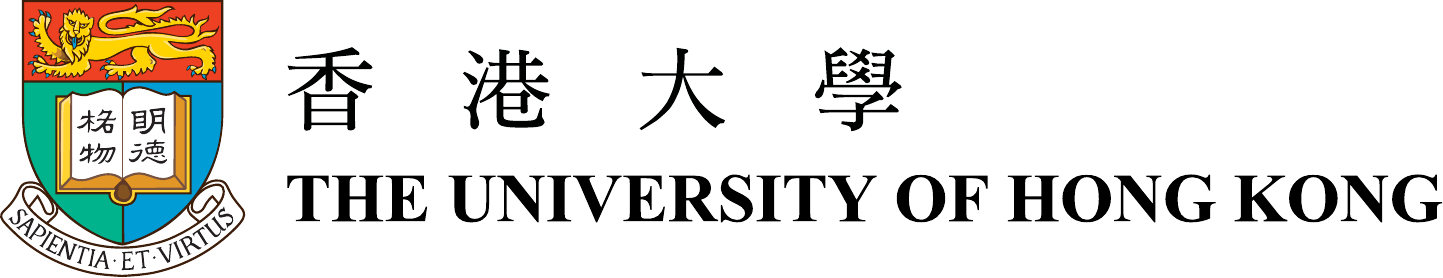}
\end{minipage}%
\begin{minipage}[b]{0.32\textwidth}
  \raggedleft\sffamily\bfseries\small\color{black!70}\reportdate\par\vspace{2pt}
\end{minipage}
\par\vspace{3pt}
{\color{pkured}\hrule height 0.4pt}
\vspace{7pt}
\begin{tcolorbox}[enhanced,colback=pkupale,colframe=pkupale,
  boxrule=0pt,arc=10pt,outer arc=10pt,boxsep=0pt,
  left=16pt,right=16pt,top=9pt,bottom=9pt]
{\centering\sffamily\bfseries\fontsize{19}{22}\selectfont\color{pkubrand}
Hybrid3D-RL: Hybrid-Space Reinforcement Learning\\
for High-Fidelity 3D Generation\par}
\vspace{8pt}
{\centering\sffamily\bfseries\fontsize{10}{14}\selectfont
Jiaye Fu$^{1,2}$,\quad Youtian Lin$^{3}$,\quad Shuang Wu$^{3}$,\quad Jiachen Qian$^{4,2}$,\\
Siwei Ma$^{1}$,\quad Feihu Zhang$^{2}$,\quad Jiaqi Zhang$^{1,\dagger}$,\quad Yao Yao$^{3,\ddagger}$\par}
\vspace{4pt}
{\centering\small
$^{1}$Peking University\qquad $^{2}$Envision AI\\
$^{3}$Nanjing University\qquad $^{4}$The University of Hong Kong\par}
\vspace{4pt}
{\centering\footnotesize
Work done during an internship at Envision AI.\\
$^{\dagger}$Corresponding author.\qquad $^{\ddagger}$Technical lead.\par}
\vspace{8pt}
\begin{abstract}
Reinforcement-learning post-training has become a standard approach for improving image and video generation, yet its extension to high-fidelity 3D generation remains challenging. Reward signals computed only from rendered images cannot fully characterize geometric quality, while direct supervision with explicit 3D metrics is ill-posed for single-image generation because unobserved regions have no uniquely determined geometry. We introduce \textbf{Hybrid3D-RL}, a hybrid-space post-training framework for VoxSet-based 3D generation. Its first component, the \textbf{Implicit Latent Reward Model (I-LRM)}, reuses the geometric prior of a pre-trained generator to assess mesh quality directly from latent representations. We train this model without human annotation using preference pairs constructed through multi-granularity VAE re-encoding. Its second component, \textbf{HRPO} (\textbf{H}ybrid-space \textbf{R}anking \textbf{P}reference \textbf{O}ptimization), separates online rollout from reward evaluation in a modular training pipeline. HRPO combines an explicit appearance reward measured from a camera-corrected rendering with the implicit latent reward, and optimizes stochastic flow trajectories using relative advantages and reference-policy regularization. Experiments demonstrate reliable latent quality discrimination and consistent improvements in image-to-3D generation across quantitative and qualitative evaluations.
\end{abstract}

\vspace{9pt}
\noindent\makebox[\linewidth][c]{\includegraphics[width=\linewidth]{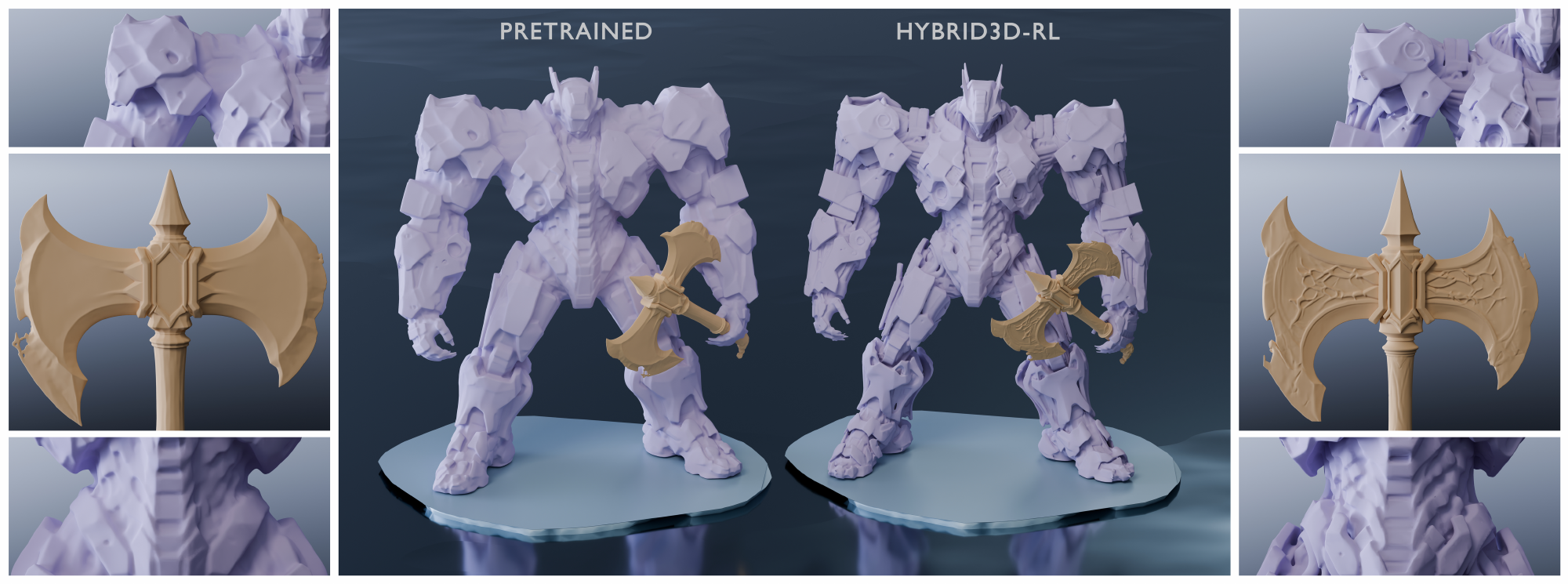}}\par
\begingroup
\captionsetup{hypcap=false,font=footnotesize,skip=3pt}
\captionof{figure}{We introduce \textbf{Hybrid3D-RL}, a hybrid-space reinforcement-learning framework for higher-quality 3D generation.}
\label{fig:teaser}
\endgroup
\end{tcolorbox}
\endgroup
  \end{minipage}}\par

\section{Introduction}

Recent advances in 3D content generation, driven by diffusion models and large-scale datasets~\citep{objaverse,objaverse-xl}, have enabled state-of-the-art methods~\citep{3dshape2vecset,clay,hunyuan3d_2_1,trellis,direct3d-s2} to synthesize high-fidelity 3D assets from text or image inputs. Despite this progress, aligning generated 3D content with human preferences and quality standards remains an open problem. In 3D, such preferences often concern subtle geometry, topology, and image-mesh alignment failures that standard metrics miss. In 1D and 2D domains, reinforcement learning from human feedback (RLHF) has become a standard post-training technique~\citep{instructgpt,llama3,imagereward,hpsv2}, where a reward model is trained on preference data and the policy is then optimized with a variety of algorithms, such as PPO~\citep{ppo}, DPO~\citep{dpo}, and GRPO~\citep{deepseekmath}. These techniques have substantially improved the output quality of language and image generation models, raising a natural question: \textit{can we bring similar capabilities to 3D generation?}

Recent reinforcement-learning approaches have demonstrated the value of post-training for improving mesh quality~\citep{deepmesh,meshrft,meshpro}. Some methods construct preference pairs in advance using human judgments or geometric quality scores~\citep{deepmesh,meshrft}, while others employ rule-based rewards for surface integrity, topological regularity, and consistency with 3D observations~\citep{meshpro}. These designs have advanced the generation of explicit, artist-style meshes. Extending this progress to high-resolution latent 3D generation introduces a complementary objective: recovering fine geometric details while remaining faithful to a single input image. In this setting, the visible surface provides direct evidence, whereas unobserved regions admit multiple plausible completions. Structural quality rewards and image-conditioned consistency therefore capture different aspects of the desired output. This motivates a post-training framework that combines feedback from the observed view with a learned prior over complete shape quality, and constructs geometric preferences without manual quality annotation.

We introduce \textbf{Hybrid3D-RL}, a post-training framework that combines rewards from explicit image space and implicit latent space. We first develop an \textbf{Implicit Latent Reward Model (I-LRM)} that attaches a lightweight reward head to intermediate features of a pre-trained VoxSet generator. These features encode geometric priors learned from large-scale 3D data and allow the model to score fine-grained mesh quality without decoding each candidate. We construct its preference data automatically through multi-granularity VAE re-encoding, where compression differences yield controlled quality variations ranging from coarse to subtle.

We then propose \textbf{HRPO}, short for \textbf{Hybrid-space Ranking Preference Optimization}. HRPO organizes online post-training into grouped trajectory sampling, hybrid reward evaluation, and flow-policy optimization. Its explicit appearance reward decodes a terminal latent, renders the mesh from the corrected conditioning camera, and evaluates the similarity between the rendered mesh and the input image. This view-aligned design supervises only observable evidence rather than imposing a full-shape 3D target. The frozen I-LRM scores the terminal latent directly, supplying a learned prior over geometric fidelity, including regions not explained by the visible view. HRPO compares candidates using the fused reward and updates the flow policy with group-relative advantages and a reference-policy constraint, following the stochastic flow optimization formulation of Flow-GRPO~\citep{flowgrpo}.

Experiments evaluate latent reward discrimination across noise levels and downstream image-to-3D generation using Uni3D, OpenShape, and ULIP-2. Hybrid3D-RL improves all three metrics over the pre-trained generator and produces cleaner, more detailed geometry in qualitative comparisons. Our contributions are:
\begin{itemize}[leftmargin=*,noitemsep,topsep=0pt]
    \item We introduce \textbf{Hybrid3D-RL}, a hybrid-space reinforcement-learning framework for post-training high-fidelity VoxSet-based 3D generators.
    \item We propose \textbf{I-LRM} that uses pre-trained geometric features and automatically curated multi-granularity preferences for decoding-free quality assessment.
    \item We develop \textbf{HRPO}, a hybrid-space ranking preference optimization method that combines camera-aligned appearance supervision with an implicit latent quality prior.
    \item Experiments on image-to-3D generation demonstrate improved Uni3D, OpenShape, and ULIP-2 scores over the pre-trained model and competitive methods.
\end{itemize}

\section{Related Work}
\label{sec::related_work}

\subsection{Native 3D Generation}
Recent 3D generation has converged on two native latent-space paradigms. VecSet-based methods~\citep{3dshape2vecset,clay,michelangelo,hunyuan3d_2_1,hunyuan3d_2_5,triposg} compress shapes into fixed-length coordinate-free latent vectors and apply diffusion in this space, though scaling the VecSet size for higher fidelity incurs steep computational costs. Voxel-based methods~\citep{trellis,direct3d-s2,triposf,trellis2,xcube} assign tokens to spatially localized regions, enabling finer local geometry at the expense of cubic memory growth with resolution; coarse-to-fine strategies~\citep{ultra3d,lattice,ultrashape} mitigate this through multi-stage generation. Despite rapid progress in native 3D generation quality, effective post-training alignment with human preferences remains an open challenge.

\subsection{Reinforcement Learning in 3D Generation}
Existing 3D post-training methods commonly rely on rendered observations or explicit mesh measurements. DreamReward~\citep{dreamreward,dreamrewardx} scores rendered views, and DreamCS~\citep{dreamcs} introduces structural guidance for score-distillation-based generation. DeepMesh~\citep{deepmesh} and Mesh-RFT~\citep{meshrft} apply preference optimization to explicit mesh sequences. Mesh-Pro~\citep{meshpro} uses rule-based geometric rewards for artist-style meshes. For single-image generation, however, full-shape explicit metrics can penalize plausible geometry in unobserved regions. Our method instead combines supervision from a corrected observed view with a learned latent prior over complete shape quality.

\subsection{Generative Model Post-Training}
Preference-based post-training has expanded from language models~\citep{instructgpt,dpo,deepseekmath} to diffusion and flow generators. Learned visual rewards~\citep{imagereward,hpsv2} support both direct preference learning and online policy optimization. Diffusion-DPO~\citep{diffusiondpo} adapts direct preference optimization to diffusion models through a denoising-based objective on preferred and dispreferred samples. Flow-DPO~\citep{flow-dpo} extends preference optimization to rectified-flow video generators using human feedback. These approaches provide a way to learn from pre-collected pairwise preferences without online reward evaluation during each policy update.

Online methods instead evaluate samples from the evolving policy. Flow-GRPO~\citep{flowgrpo} introduces stochastic sampling through an ODE-to-SDE conversion and applies group-relative policy optimization to flow matching models. Dense-GRPO~\citep{deng2026densegrpo} further estimates step-wise reward gains from intermediate clean predictions and adjusts exploration according to the reward signal, providing more localized feedback along the denoising trajectory. LPO~\citep{lpo} and PRFL~\citep{prfl} reuse pre-trained generative features for latent reward evaluation, efficiently exploiting learned priors without decoding samples solely for reward scoring. This motivates I-LRM, but image-to-3D generation places strong demands on fidelity to the conditioning image. Our compression-derived latent preferences supervise geometric refinement without directly constraining whether the refined details match that image. HRPO therefore combines the latent geometric prior with camera-aligned explicit appearance feedback, jointly encouraging geometric quality and image--geometry consistency.

\section{Methodology}

\subsection{Overview}
Hybrid3D-RL consists of an implicit latent-space quality model and a hybrid-space reinforcement-learning procedure. We first describe the automated preference data used to train the I-LRM in Sec.~\ref{sec:method::data_c}. Section~\ref{sec:method::rm} introduces its architecture and training objective. Section~\ref{sec:method::hrpo} then presents HRPO, which combines grouped online rollout with explicit appearance and implicit latent rewards.

\subsection{Data Curation}
\label{sec:method::data_c}
\begin{figure}[!t]
  \centering
  \includegraphics[width=0.92\linewidth]{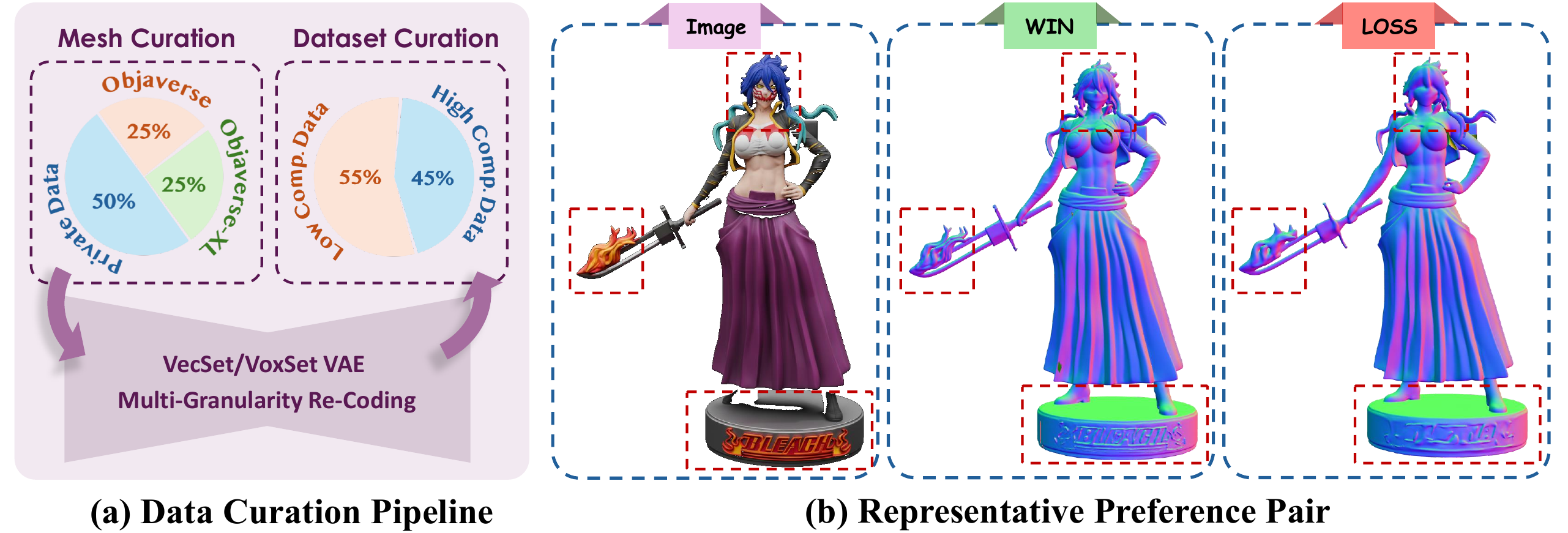}
  \caption{Mesh quality comparison data. (a) Automated construction pipeline. (b) Representative preference pairs.}
  \label{fig:data_curation}
\end{figure}

Our source meshes comprise $25\%$ Objaverse~\citep{objaverse}, $25\%$ Objaverse-XL~\citep{objaverse-xl}, and $50\%$ licensed private data. As illustrated in Figure~\ref{fig:data_curation}, we construct preference pairs automatically by encoding and decoding each mesh with a pre-trained 3D VAE at multiple latent resolutions. Resolution-dependent compression provides a controlled quality hierarchy: reconstructions with more latent tokens generally preserve finer geometry and are designated as winners over lower-resolution reconstructions.

We partition the Mesh Quality Comparison Data according to the latent-token gap within each pair. Pairs with a large gap form the High-Comparison Data and account for $45\%$ of the dataset, while pairs with a smaller gap form the Low-Comparison Data and constitute the remaining $55\%$. The former captures pronounced quality differences, whereas the latter emphasizes subtle geometric distinctions. Representative pairs are shown in Figure~\ref{fig:data_curation}(b).

\subsection{I-LRM: Implicit Latent Reward Model}
\label{sec:method::rm}

The I-LRM evaluates intrinsic mesh quality from the native representation of a pre-trained VoxSet generator. It reuses the generator's geometric prior and predicts a scalar reward from intermediate features, avoiding mesh decoding and rendering during latent reward evaluation.

\begin{figure}[!t]
  \centering
  \includegraphics[width=\textwidth]{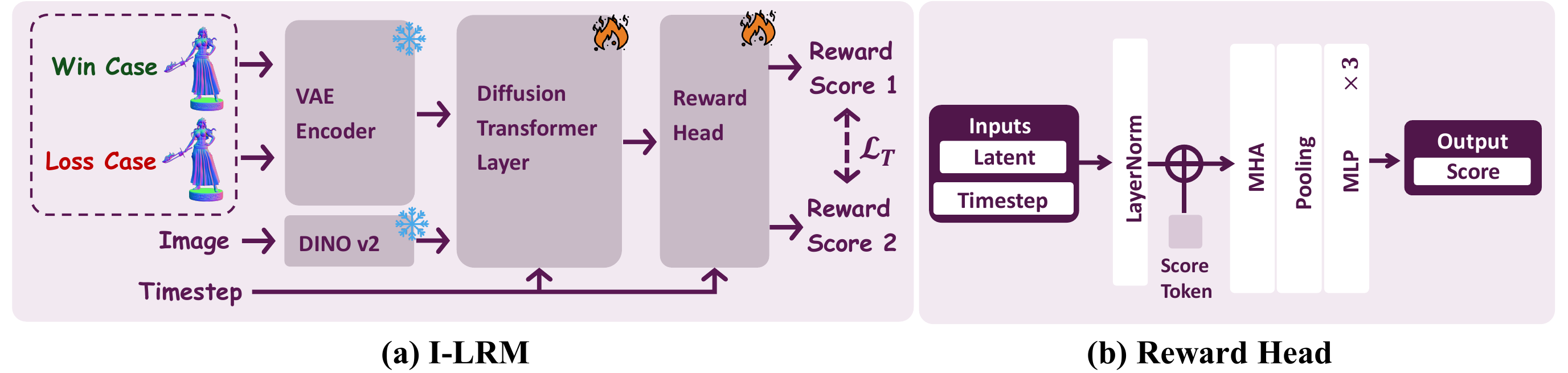}
  \caption{
    \textbf{I-LRM framework.} \textbf{(a)} Preference pairs are encoded into VoxSet latents and scored using a diffusion transformer and a reward head. \textbf{(b)} Reward-head design with a learnable score token, LayerNorm, multi-head attention, pooling, and an MLP for scalar quality prediction.
  }
  \label{fig:framework}
\end{figure}

\paragraph{Model Architecture.}
As illustrated in Figure~\ref{fig:framework}(a), a frozen VAE encoder maps a mesh $M$ to its native latent $\mathbf{z}_0\in\mathbb{R}^{N\times d_z}$, while a frozen DINOv2 encoder~\citep{dinov2} extracts image tokens $\mathbf{c}\in\mathbb{R}^{L\times d_c}$ from the conditioning image $I$. To support quality assessment along the flow trajectory, we sample $\tau\sim\mathcal{U}(0,1)$ and Gaussian noise $\boldsymbol{\epsilon}\sim\mathcal{N}(\mathbf{0},\mathbf{I})$:
\begin{equation}
\mathbf{z}_{\tau}=(1-\tau)\mathbf{z}_0+\tau\boldsymbol{\epsilon}.
\label{eq:noisy_latent}
\end{equation}
The noisy latent, timestep, voxel coordinates, and image tokens are processed by the first eight blocks of the pre-trained DiT:
\begin{equation}
\mathbf{H}=\mathrm{DiT}_{1:8}\!\left(\mathbf{z}_{\tau},\tau,\mathbf{c}\right)
\in\mathbb{R}^{(N+1)\times d}.
\label{eq:dit_backbone}
\end{equation}
As detailed in Figure~\ref{fig:framework}(b), the reward head normalizes $\mathbf{H}$, aggregates it with learnable score queries, and maps the pooled representation to a scalar:
\begin{equation}
r_{\phi}=g_{\phi}\!\left(\mathrm{Pool}\!\left(\mathbf{Q},\mathrm{LN}(\mathbf{H})\right)\right).
\label{eq:quality_path}
\end{equation}

\paragraph{Training Objective.}
For a comparison $(I,M_a,M_b,y)\sim\mathcal{D}_q$, where $y=1$ indicates that $M_a$ is preferred, the model predicts $r_a$ and $r_b$ and is trained with a Bradley--Terry loss:
\begin{equation}
\mathcal{L}_{\mathrm{BT}}
=-\mathbb{E}_{\mathcal{D}_q}\!\left[
y\log\sigma(r_a-r_b)+(1-y)\log\sigma(r_b-r_a)
\right].
\label{eq:bt_loss}
\end{equation}
We regularize the reward scale with
$\mathcal{L}_{\mathrm{reg}}=\mathbb{E}_{\mathcal{D}_q}[r_a^2+r_b^2]$.
The complete objective is
\begin{equation}
\mathcal{L}_T
=\lambda_{\mathrm{BT}}\mathcal{L}_{\mathrm{BT}}
+\lambda_{\mathrm{reg}}\mathcal{L}_{\mathrm{reg}}.
\label{eq:final_loss}
\end{equation}

\subsection{HRPO: Hybrid-space Ranking Preference Optimization}
\label{sec:method::hrpo}

\begin{figure}[!t]
  \centering
  \includegraphics[width=0.92\linewidth]{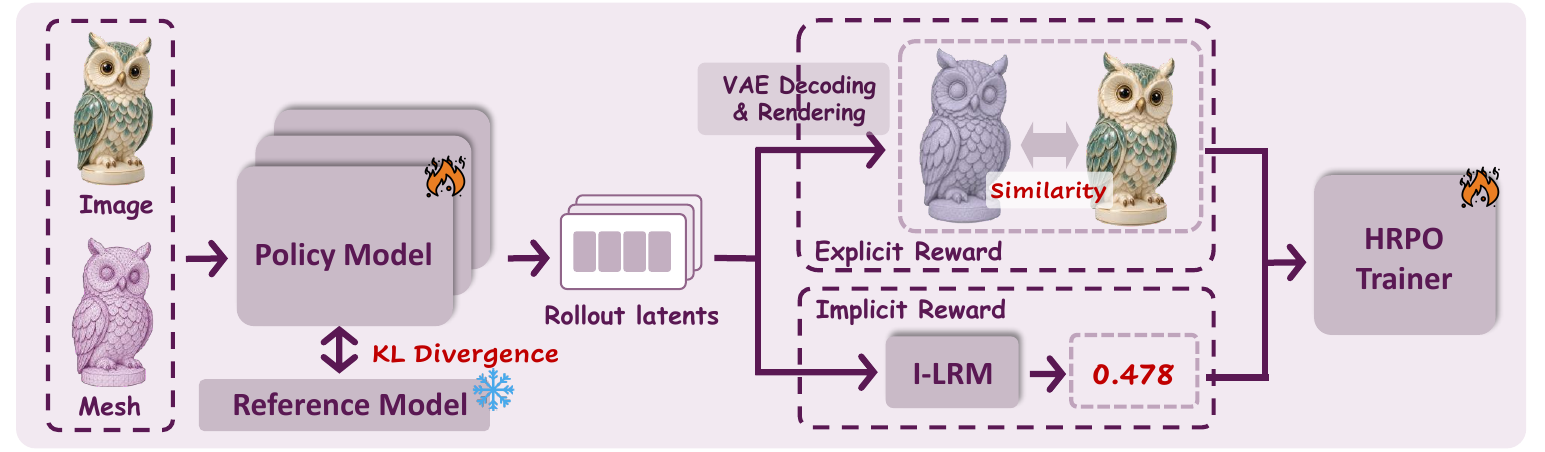}
  \caption{HRPO framework. Generated latents receive explicit rendered-view similarity and implicit latent quality rewards, which guide policy updates with frozen-reference regularization.}
  \label{fig:details::hrpo_pipeline}
\end{figure}

HRPO post-trains the VoxSet flow policy using candidate rankings induced jointly by observable appearance and implicit 3D quality. Given an image condition, the policy generates a group of stochastic flow trajectories. Each terminal latent is evaluated by two complementary reward branches, and the fused reward is converted into a relative advantage for policy optimization. Figure~\ref{fig:details::hrpo_pipeline} summarizes the framework.

\subsubsection{Hybrid Reward Design}
\label{sec:method::hrpo::reward}

\paragraph{Explicit Appearance Reward.}
Direct supervision with a full-shape 3D metric is not well suited to single-image generation: only the visible surface is supported by the observation, while occluded geometry may admit multiple plausible completions. Penalizing all unseen regions against one target mesh imposes arbitrary supervision. We instead decode the terminal latent, transform the mesh into the conditioning-camera coordinate system, and render it from the corrected input view. Let $\widehat I_i$ be this rendering for candidate $i$. The explicit reward combines identity-sensitive and semantic visual similarity:
\begin{equation}
r^{(i)}_{\mathrm{app}}
=0.6\,s_{\mathrm{ID}}(I,\widehat I_i)
+0.4\,s_{\mathrm{DINO}}(I,\widehat I_i).
\label{eq:appearance_reward}
\end{equation}
We compute $s_{\mathrm{ID}}$ with ID-Sim~\citep{Chae_2026_CVPR} using its default DINOv3 ViT-L/16 model and released pre-trained weights, without additional fine-tuning. The semantic score $s_{\mathrm{DINO}}$ uses a separate frozen DINOv3~\citep{simeoni2025dinov3} ViT-L/16 encoder with its released pre-trained weights. This camera-aligned 2D signal evaluates whether the generated visible geometry explains the evidence in the conditioning image without prescribing an unobserved back surface. Camera correction reduces viewpoint mismatch as a source of score variation, making the comparison more directly sensitive to the candidate's visible structure.

\paragraph{Implicit Latent Reward.}
The I-LRM reliably distinguishes reconstructions across VAE granularities and therefore supplies a learned prior over complete mesh quality. It scores the clean terminal latent directly, together with its voxel coordinates $\mathbf{v}_i$ and image context $\mathbf{c}$:
\begin{equation}
r^{(i)}_{\mathrm{lat}}
=\mathcal{R}_{\phi}\!\left(\mathbf{z}^{(i)}_{\mathrm{term}},
\mathbf{v}_i,\mathbf{c}\right),
\label{eq:latent_reward}
\end{equation}
where $\mathcal{R}_{\phi}$ is frozen during HRPO. This branch requires neither VAE re-encoding nor rendering and complements the view-specific appearance signal with implicit geometric knowledge. The latent score supplies a learned quality preference for the complete shape while leaving its unobserved geometry unconstrained by any particular ground-truth completion.

\paragraph{Hybrid Reward and Flow Optimization.}
For valid decoded and rendered candidates, the terminal reward is
\begin{equation}
R_i=\lambda_{\mathrm{app}}r^{(i)}_{\mathrm{app}}
+\lambda_{\mathrm{lat}}r^{(i)}_{\mathrm{lat}},
\qquad
\lambda_{\mathrm{app}}=\lambda_{\mathrm{lat}}=0.5.
\label{eq:hybrid_reward}
\end{equation}
Failed decoding, rendering, or coverage checks trigger resampling and discard the trajectory. Only after collecting $G$ valid candidates do we compute rewards and normalized, clipped group-centered advantages $A_i$. Update direction depends on advantage, not the raw I-LRM score's sign.

For a selected stochastic flow transition at step $k$, let
$\rho_{i,k}(\theta)=
\exp(\log p_{\theta}(\mathbf{z}_{k+1}^{(i)}|\mathbf{z}_{k}^{(i)},I)
-\log p_{\mathrm{old}}(\mathbf{z}_{k+1}^{(i)}|\mathbf{z}_{k}^{(i)},I))$.
Following \citet{flowgrpo}, HRPO minimizes
\begin{equation}
\mathcal{L}_{\mathrm{HRPO}}
=-\mathbb{E}_{i,k}\!\left[
\min\!\left(\rho_{i,k}A_i,
\mathrm{clip}(\rho_{i,k},1-\epsilon,1+\epsilon)A_i\right)
\right]
+\beta_{\mathrm{ref}}\,
\mathbb{E}_{i,k}\!\left[
D_{\mathrm{KL}}\!\left(p_{\theta}\|p_{\mathrm{ref}}\right)
\right],
\label{eq:hrpo_loss}
\end{equation}
where clipping limits policy changes and the frozen reference preserves the pre-trained generative prior.

\FloatBarrier
\section{Experiments}
\label{sec:experiments}

\subsection{Experimental Setup}
\label{sec:exp::setup}

\paragraph{Implementation Details.}
For Stage~1, we directly adopt the default settings of Hunyuan3D-2.1~\citep{hunyuan3d_2_1}, with a VecSet latent sequence of $4096$ tokens. For Stage~2, following the architectural design of UltraShape~\citep{ultrashape}, we build a 4B-parameter DiT and a 3B-parameter VAE. For HRPO post-training, we optimize the Stage~2 DiT using AdamW with a learning rate of $10^{-6}$, while keeping the VAE, reward models, and reference policy frozen. Each conditioning image is used to collect a group of four valid candidates using $20$ stochastic flow steps per rollout; eight transitions per accepted trajectory are randomly selected for optimization. We set the policy clip range to $0.001$ and the reference KL coefficient to $0.04$. We train I-LRM on 16 NVIDIA A800 GPUs for 12 hours and perform HRPO post-training on 16 NVIDIA A800 GPUs for 2 days.

\paragraph{Training Data.}
For pretraining, our model is trained on $520$K meshes from Objaverse-XL~\citep{objaverse-xl} and private licensed meshes. From this corpus, we randomly sample $10$K meshes to construct the I-LRM training data using the multi-granularity VAE re-encoding pipeline in Sec.~\ref{sec:method::data_c}. We independently sample $4$K image-conditioned examples from the same corpus for HRPO training and use them for online candidate generation and policy optimization.

\subsection{I-LRM Evaluation}
\label{sec:exp::reward}

We evaluate the I-LRM on $1{,}000$ held-out preference pairs from the Mesh Quality Comparison Data. For each pair, we sample a timestep $\tau$ and perturb the clean latents with Gaussian noise following Eq.~\eqref{eq:noisy_latent}. Pairwise ranking accuracy is the proportion of comparisons for which the I-LRM assigns a higher score to the higher-quality reconstruction. To characterize reward reliability along the generation trajectory, we divide $\tau\in[0,1]$ into five equal-width intervals and report both per-interval and overall accuracy in Table~\ref{tab:exp::latent_reward}. For the I-LRM evaluations in Sections~\ref{sec:exp::reward} and~\ref{sec:details::ilrm_human_agreement}, all generated meshes are re-encoded with the same VAE and scored in a shared latent representation, rather than compared using their originating models' token counts or voxel-support layouts. During HRPO training, I-LRM directly scores generated latents already expressed in this VAE representation.

\subsection{Quantitative Evaluation of HRPO}
\label{sec:exp::hrpo}

For image-to-3D generation, we evaluate on 90 input images from real photographs, web-collected images, and AI-generated images. We evaluate Hybrid3D-RL against Hunyuan3D-2.1~\citep{hunyuan3d_2_1}, Direct3D-S2~\citep{direct3d-s2}, UltraShape~\citep{ultrashape}, and TRELLIS.2~\citep{trellis2} on the same $90$ test images. Following Direct3D-S2, we use Uni3D~\citep{uni3d}, OpenShape~\citep{liu2023openshape}, and ULIP-2~\citep{ulip-2} as image-referenced shape-alignment metrics. Each metric encodes the conditioning image and a point cloud sampled from the generated mesh into a shared feature space, then measures their cosine similarity. Scores are averaged over the test set. These metrics assess consistency with the input image without requiring a ground-truth mesh. As shown in Table~\ref{tab:exp::hrpo}, Hybrid3D-RL improves all three scores over the Pretrained Model and achieves the highest scores among the evaluated methods. All methods use the same ULIP-2 checkpoint, point-cloud sampling, normalization, and image preprocessing.

\begin{table}[!t]
\centering
\small
\caption{Pairwise ranking accuracy (\%) of the I-LRM across timestep intervals on held-out preference pairs.}
\label{tab:exp::latent_reward}
\begin{tabularx}{\textwidth}{@{}*{6}{Y}@{}}
\toprule
\multicolumn{5}{c}{\textbf{Timestep Interval ($\tau$)}} & \\
\cmidrule(lr){1-5}
$[0,0.2)$ & $[0.2,0.4)$ & $[0.4,0.6)$ & $[0.6,0.8)$ & $[0.8,1.0]$ & \textbf{Overall} \\
\midrule
96.80 & 96.60 & 92.50 & 81.30 & 73.40 & 88.12 \\
\bottomrule
\end{tabularx}
\end{table}

\begin{table}[!t]
\centering
\small
\caption{Quantitative comparison on the shared $90$-image test suite. Values are means across random seeds.}
\label{tab:exp::hrpo}
\begin{tabularx}{\textwidth}{@{}p{0.36\textwidth}*{3}{Y}@{}}
\toprule
\textbf{Method} & \textbf{Uni3D $\uparrow$} & \textbf{OpenShape $\uparrow$} & \textbf{ULIP-2 $\uparrow$} \\
\midrule
Hunyuan3D-2.1~\citep{hunyuan3d_2_1} & 0.3658 & 0.2283 & 0.2287 \\
Direct3D-S2~\citep{direct3d-s2} & 0.3652 & 0.2274 & 0.2273 \\
UltraShape-1.0~\citep{ultrashape} & 0.3678 & 0.2303 & 0.2295 \\
TRELLIS.2~\citep{trellis2} & 0.3661 & 0.2301 & 0.2874 \\
\midrule
Pretrained Model & 0.3657 & 0.2275 & 0.2865 \\
Ours (Hybrid3D-RL) & \textbf{0.3730} & \textbf{0.2348} & \textbf{0.2920} \\
\bottomrule
\end{tabularx}
\end{table}

\begin{figure}[!t]
\centering
\includegraphics[width=\textwidth]{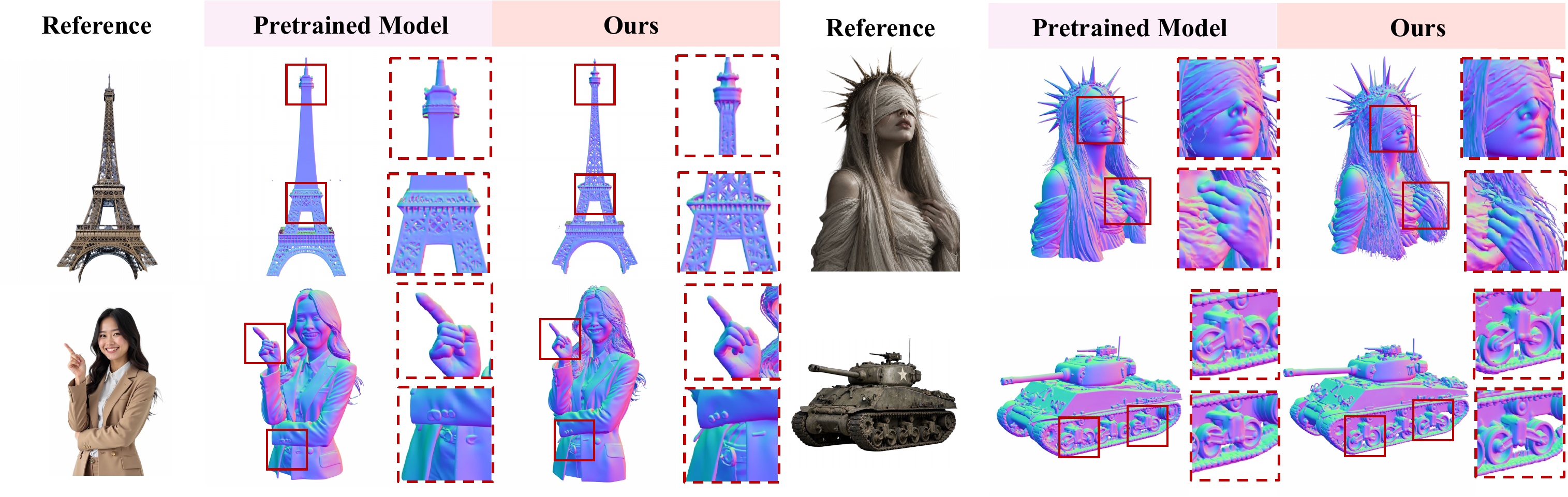}
\caption{Real-world input comparisons with the pre-trained model. Highlighted regions show local geometric differences after post-training.}
\label{fig:exp::realworld_pretrained}
\end{figure}

\subsection{Subjective Evaluation}
\label{sec:exp::subjective}

We conduct two user studies on image-conditioned 3D generation, assessing \emph{Geometric Quality} and \emph{Image--Geometry Consistency}. The first study collects $1$--$5$ ratings for five methods. The second compares the pre-trained model with ours and records a preference or tie for each criterion. In both studies, method names were hidden and mesh presentation order was randomized. These results complement the qualitative comparisons below.

\begin{figure}[!t]
  \centering
  \includegraphics[width=\textwidth]{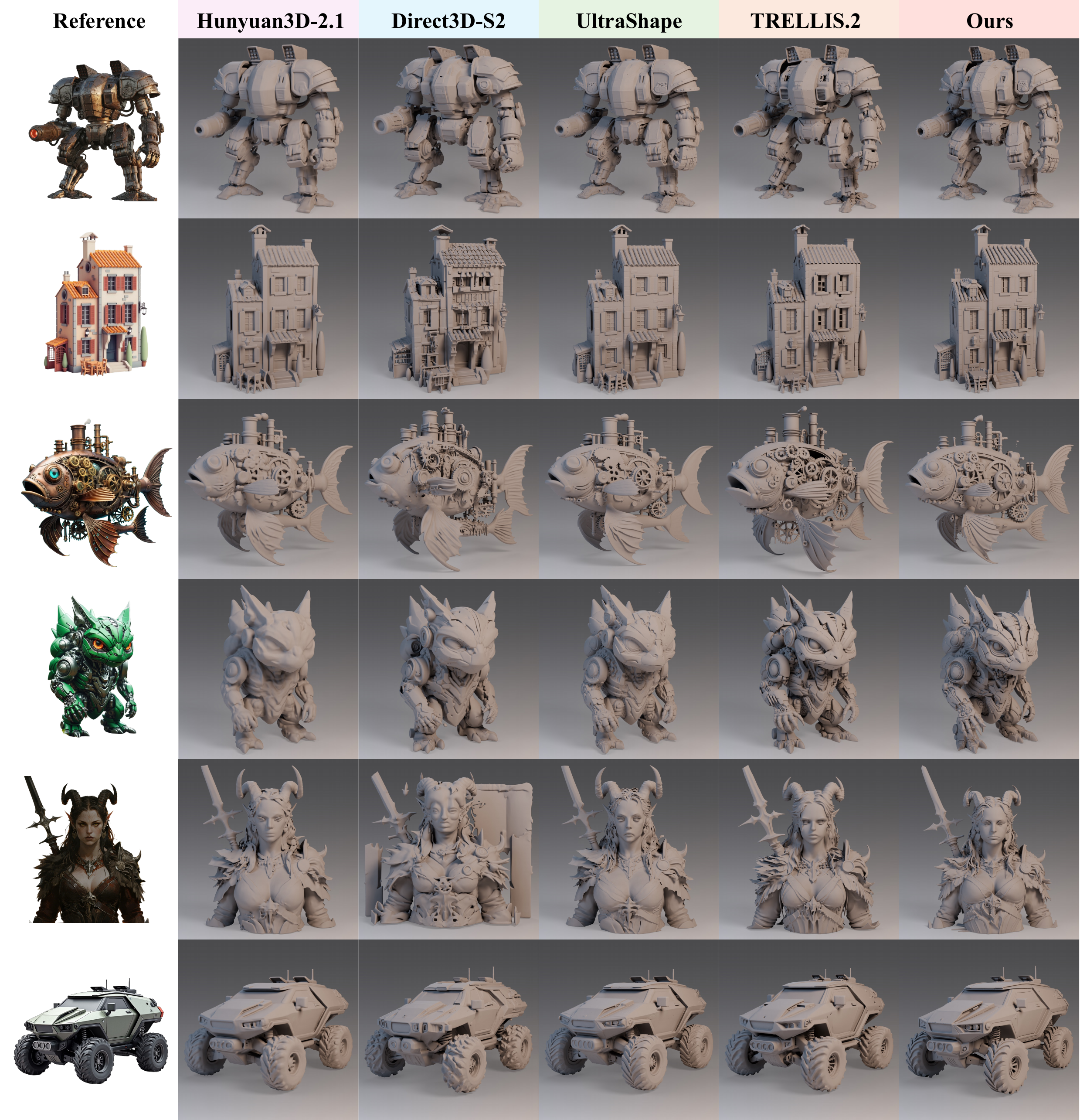}
  \caption{Qualitative comparison with recent image-to-3D methods. Hybrid3D-RL produces cleaner surfaces, more complete structures, and finer local geometry.}
  \label{fig:exp::qualitative_comparison}
\end{figure}

\begin{figure}[!t]
\centering
\includegraphics[width=\textwidth]{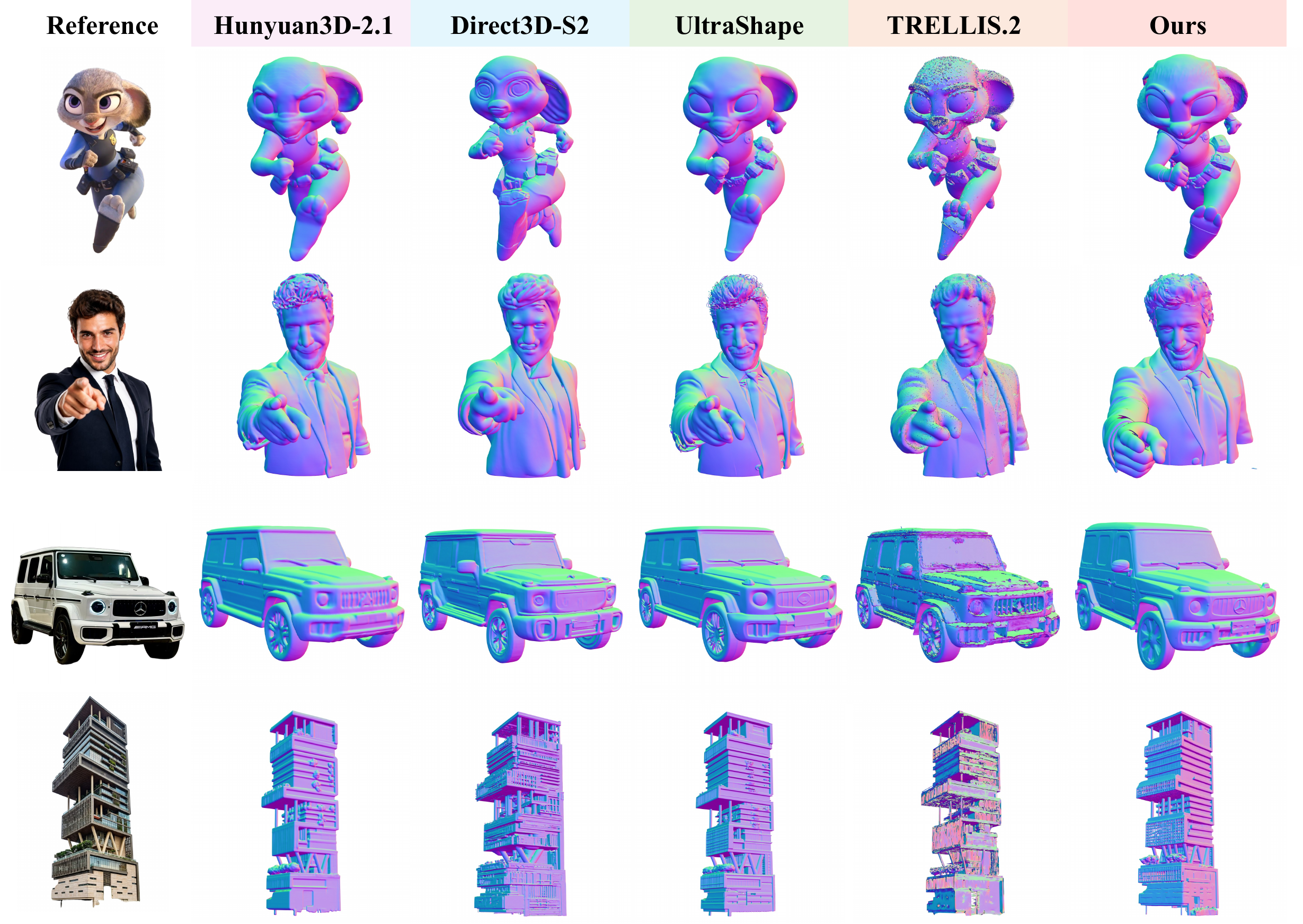}
\caption{Additional comparisons with recent methods on diverse inputs, including real-world photographs. Reference images and generated geometry are shown side by side.}
\label{fig:exp::realworld_methods}
\end{figure}

Figure~\ref{fig:exp::realworld_pretrained} compares Hybrid3D-RL with the pre-trained model on real-world inputs. Compared with recent image-to-3D methods in Figure~\ref{fig:exp::qualitative_comparison}, Hybrid3D-RL produces more complete structures, cleaner surfaces, and finer local geometry, particularly in thin parts and high-frequency surface regions. Figure~\ref{fig:exp::realworld_methods} shows additional comparisons with these methods on real-world photographs. These visual differences complement the feature-based metrics by revealing geometric quality that is difficult to summarize with a single score.

Detailed results of our user studies are provided in Section~\ref{sec:details::user_study}. Section~\ref{sec:details::qualitative} presents more detailed comparisons with the pre-trained model and additional qualitative results.

\subsection{Ablation Studies}
\label{sec:exp::ablation}

\paragraph{\textbf{The Effect of Reward Regularization.}}
\label{sec:exp::ablation::reg}

We conduct this ablation on the VoxSet-based I-LRM. We ablate the $\ell_2$ reward regularizer $\lambda_{reg}$ in the I-LRM objective (Eq.~\eqref{eq:final_loss}). We train the I-LRM with and without this term under the same data and optimization setting, then evaluate both variants using the timestep-bucketed ranking protocol described in Sec.~\ref{sec:exp::reward}. Table~\ref{tab:exp::ablation_reg} reports the resulting accuracy across the generation trajectory. The regularized model consistently achieves higher ranking accuracy, demonstrating that $\lambda_{reg}$ stabilizes reward learning and preserves reliable discrimination under noisy latent inputs.

\begin{table}[!t]
\centering
\small
\caption{Ablation of the $\ell_2$ reward regularizer $\lambda_{reg}$ on the I-LRM. Pairwise ranking accuracy (\%) is reported across timestep intervals and overall.}
\label{tab:exp::ablation_reg}
\begin{tabularx}{\textwidth}{@{}l*{6}{Y}@{}}
\toprule
 & \multicolumn{5}{c}{\textbf{Timestep Interval ($\tau$)}} & \\
\cmidrule(lr){2-6}
\textbf{Setting} & $[0,0.2)$ & $[0.2,0.4)$ & $[0.4,0.6)$ & $[0.6,0.8)$ & $[0.8,1.0]$ & \textbf{Overall} \\
\midrule
w/o $\lambda_{reg}$ & 90.80 & 89.50 & 84.90 & 78.30 & 62.40 & 81.18 \\
w/ $\lambda_{reg}$ & 96.80 & 96.60 & 92.50 & 81.30 & 73.40 & 88.12 \\
\bottomrule
\end{tabularx}
\end{table}

\begin{figure}[!t]
  \centering
  \includegraphics[width=\textwidth]{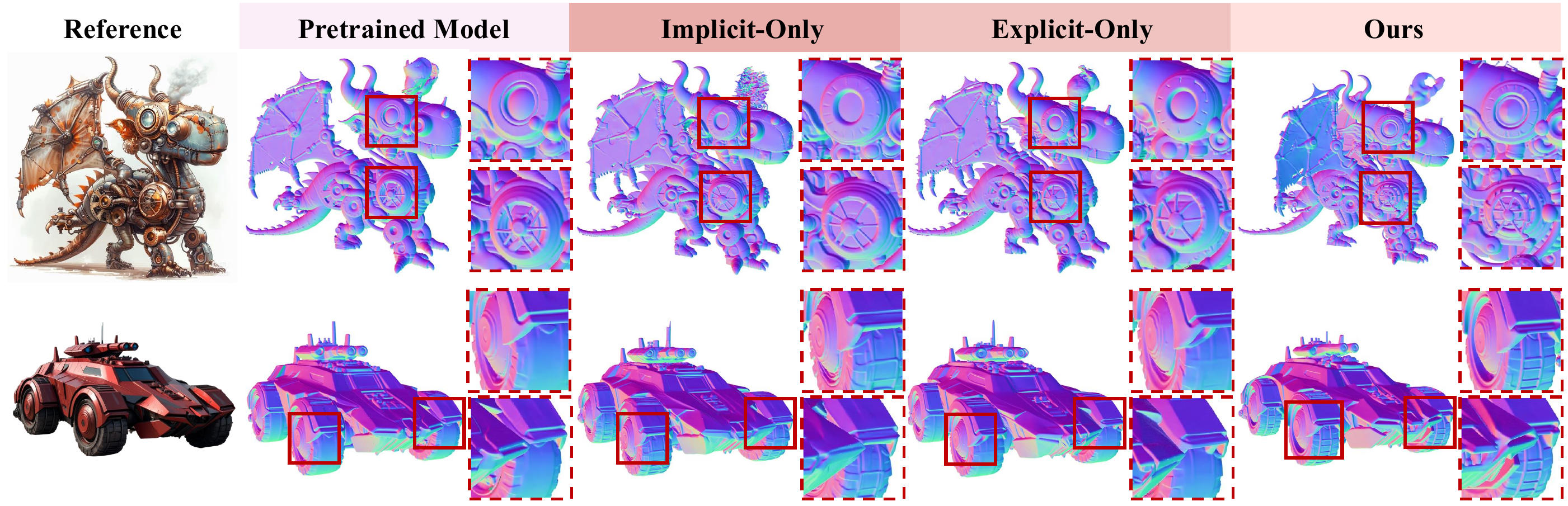}
  \caption{Qualitative ablation of reward components: the pre-trained model, implicit-only and explicit-only rewards, and our full method.}
  \label{fig:exp::ablation_rewards}
\end{figure}

\paragraph{\textbf{The Effect of Reward Components.}}
We compare the pre-trained model with explicit-only, implicit-only, and combined rewards, holding the generator, data, and optimization settings fixed. Table~\ref{tab:exp::reward_components} reports Uni3D, OpenShape, and ULIP-2 on the $90$-image test set. Combining both rewards achieves the best scores across all three metrics, while single-reward variants exhibit metric-dependent trade-offs. In Figure~\ref{fig:exp::ablation_rewards}, the combined reward better preserves local geometric details and their correspondence with the reference image, illustrating the complementary roles of latent quality assessment and appearance supervision.

\begin{table}[!t]
\centering
\small
\caption{Ablation of reward components.}
\label{tab:exp::reward_components}
\begin{tabularx}{\textwidth}{@{}p{0.36\textwidth}*{3}{Y}@{}}
\toprule
\textbf{Setting} & \textbf{Uni3D $\uparrow$} & \textbf{OpenShape $\uparrow$} & \textbf{ULIP-2 $\uparrow$} \\
\midrule
Pretrained Model & 0.3657 & 0.2275 & 0.2865 \\
\midrule
Explicit Reward Only & 0.3683 & 0.2269 & 0.2865 \\
Implicit Reward Only & 0.3674 & 0.2281 & 0.2872 \\
Ours & \textbf{0.3730} & \textbf{0.2348} & \textbf{0.2920} \\
\bottomrule
\end{tabularx}
\end{table}

\begin{table}[!t]
\centering
\small
\caption{Comparison of RL algorithms.}
\label{tab:exp::rl_algorithms}
\begin{tabularx}{\textwidth}{@{}p{0.36\textwidth}*{3}{Y}@{}}
\toprule
\textbf{Algorithm} & \textbf{Uni3D $\uparrow$} & \textbf{OpenShape $\uparrow$} & \textbf{ULIP-2 $\uparrow$} \\
\midrule
Pre-trained Model & 0.3657 & 0.2275 & 0.2865 \\
\midrule
Diffusion-DPO~\citep{diffusiondpo} & 0.3669 & 0.2286 & 0.2872 \\
Flow-DPO (online)~\citep{flow-dpo} & 0.3669 & 0.2274 & 0.2878 \\
HRPO (Ours) & \textbf{0.3730} & \textbf{0.2348} & \textbf{0.2920} \\
\bottomrule
\end{tabularx}
\end{table}

\begin{figure}[!t]
  \centering
  \includegraphics[width=\textwidth]{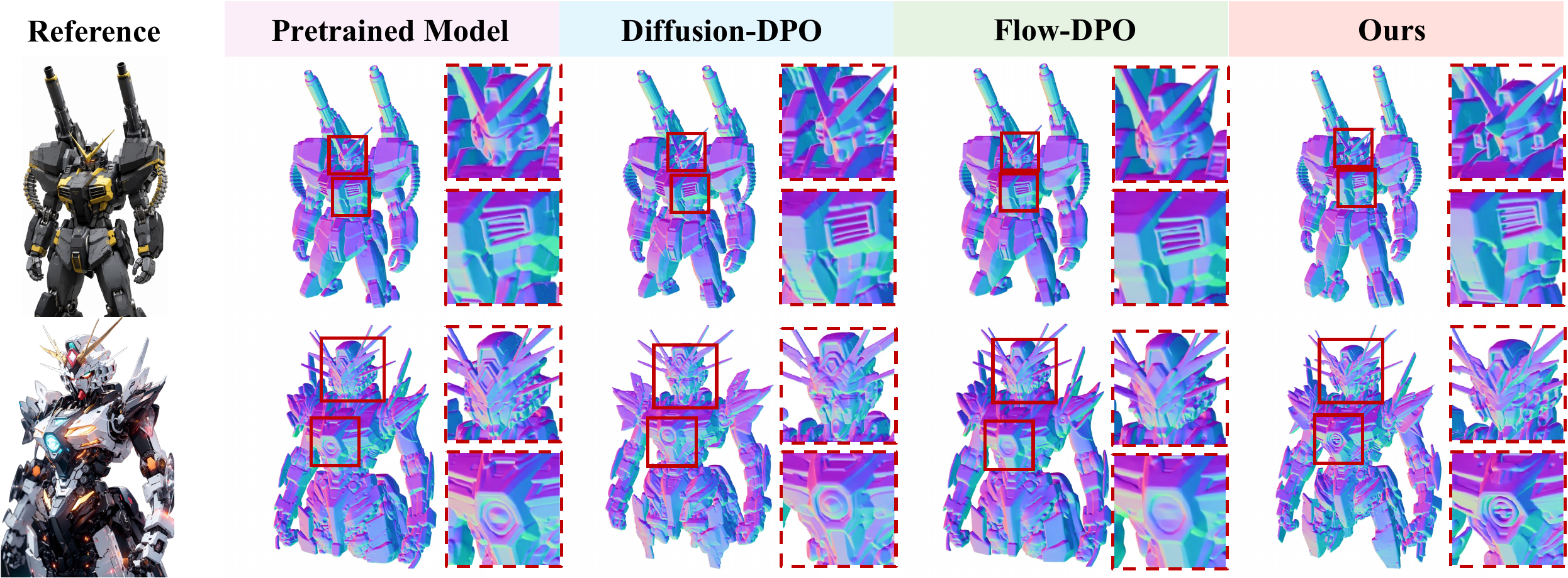}
  \caption{Qualitative comparison of the pre-trained model, offline Diffusion-DPO, online Flow-DPO, and HRPO (Ours).}
  \label{fig:exp::ablation_rl_strategy}
\end{figure}

\paragraph{\textbf{Comparison of RL Algorithms.}}
We compare Diffusion-DPO~\citep{diffusiondpo}, online Flow-DPO~\citep{flow-dpo}, and our Flow-GRPO-based HRPO using the three metrics (Table~\ref{tab:exp::rl_algorithms}). Diffusion-DPO uses the offline preference pairs from Sec.~\ref{sec:method::data_c}, without I-LRM or other reward functions. Online Flow-DPO uses the same hybrid reward as HRPO to construct preferences and a matched training budget. Figure~\ref{fig:exp::ablation_rl_strategy} shows that HRPO recovers finer geometric detail and better correspondence with the input image than Diffusion-DPO and the pre-trained model. These visual improvements complement the quantitative gains and support combining online sampling with hybrid reward supervision. We also tested Dense-GRPO~\citep{deng2026densegrpo}, whose step-wise scoring requires intermediate predictions. At early denoising steps, these predictions do not reliably decode into meshes suitable for explicit appearance scoring. Dense-GRPO is therefore unsuitable for our current decode-and-render reward pipeline and is excluded from the quantitative comparison.

\subsection{User Study Results}
\label{sec:details::user_study}

\begin{figure}[!t]
  \centering
  \includegraphics[width=\linewidth]{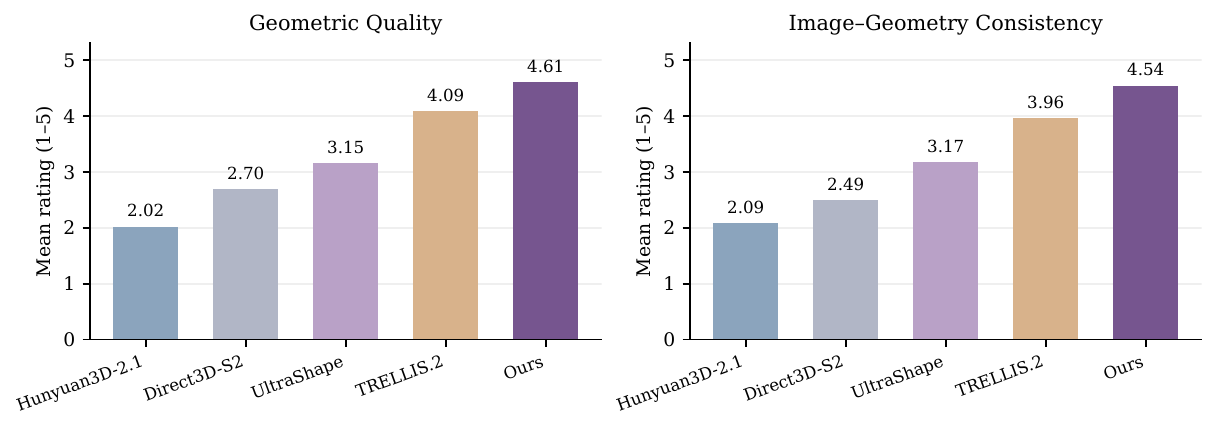}
  \caption{Mean user ratings for five methods on geometric quality and image--geometry consistency.}
  \label{fig:user_study::methods}
\end{figure}

\begin{figure}[!t]
  \centering
  \includegraphics[width=0.88\linewidth]{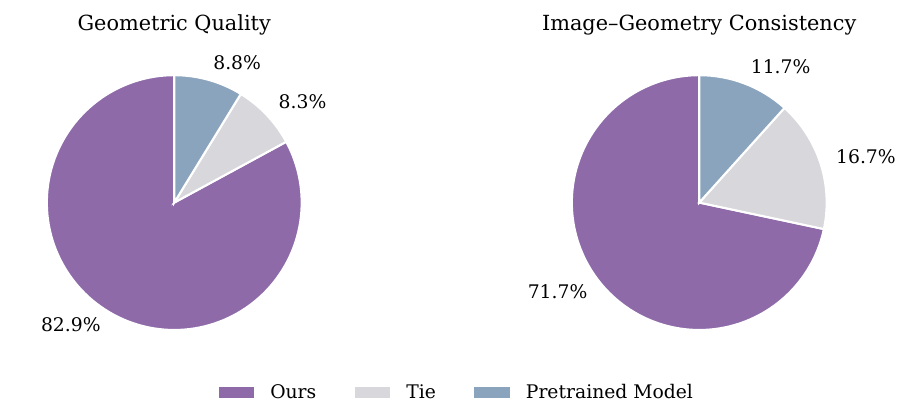}
  \caption{User preferences between our method and the pre-trained model, with ties included.}
  \label{fig:user_study::pretrained}
\end{figure}

We conduct a user study to evaluate \emph{Geometric Quality} and \emph{Image--Geometry Consistency}. Figure~\ref{fig:user_study::methods} compares our method with other methods, with participants rating each result from $1$ to $5$. Figure~\ref{fig:user_study::pretrained} compares our method with the pre-trained model through pairwise preferences. Both figures show that users generally favor our method over the competing methods and the pre-trained model on both criteria.

The studies involved 24 participants. In both studies, method names were hidden from participants and the presentation order of the meshes was randomized. For each participant and example, we subtract the TRELLIS.2 rating from the rating of our method and average these paired differences. The resulting mean-rating gain is measured in points on the 1--5 scale, not as a percentage or win rate. All 95\% CIs in this user study are percentile intervals from 50,000 crossed bootstrap resamples, independently resampling participants and examples while preserving method pairing and taking the 2.5th and 97.5th percentiles. The paired mean-rating gains are 0.521 (95\% CI [0.246, 0.779]) for geometric quality and 0.583 ([0.258, 0.883]) for image--geometry consistency. Against the pre-trained model, our win proportions are 82.9\% (95\% CI [67.5\%, 94.2\%]) and 71.7\% ([54.6\%, 85.8\%]), respectively, with ties included in the denominator.

\subsection{I-LRM Evaluation and Inference Cost}
\label{sec:details::ilrm_human_agreement}

To evaluate I-LRM beyond VAE-reconstruction preferences, we construct 140 pairs of generated meshes from the user-study annotations in Section~\ref{sec:details::user_study}. For each pair, human judgments clearly favor the same mesh in both geometric quality and image--geometry consistency. The pairs cover all compared methods, including external generators on out-of-domain evaluation data. All meshes are re-encoded with the same VAE before scoring, so the comparison uses a shared latent representation rather than the originating generators' native token counts or voxel-support layouts. We evaluate I-LRM at the noise-free endpoint, $\tau=0$ in Eq.~\eqref{eq:noisy_latent}.

I-LRM achieves \textbf{85.71\%} agreement with human preferences on these pairs. This result shows that I-LRM remains consistent with human judgments on the evaluated meshes from out-of-distribution 3D generation methods and data, further supporting its robustness and generalization beyond the reconstruction pairs used for training.

\paragraph{Inference Cost.}
On an NVIDIA L20-48GB GPU, the pair-scoring pipeline averages 3.2015 seconds per mesh, computed as half of the measured pair time. This pipeline starts from preprocessed surface data and excludes model loading and mesh-to-surface sampling. A single I-LRM forward pass takes 1.004 seconds on average. During HRPO training, the I-LRM branch directly scores each generated latent with one forward pass.

\subsection{Additional Qualitative Results}
\label{sec:details::qualitative}

\begin{figure}[!t]
  \centering
  \includegraphics[width=\linewidth]{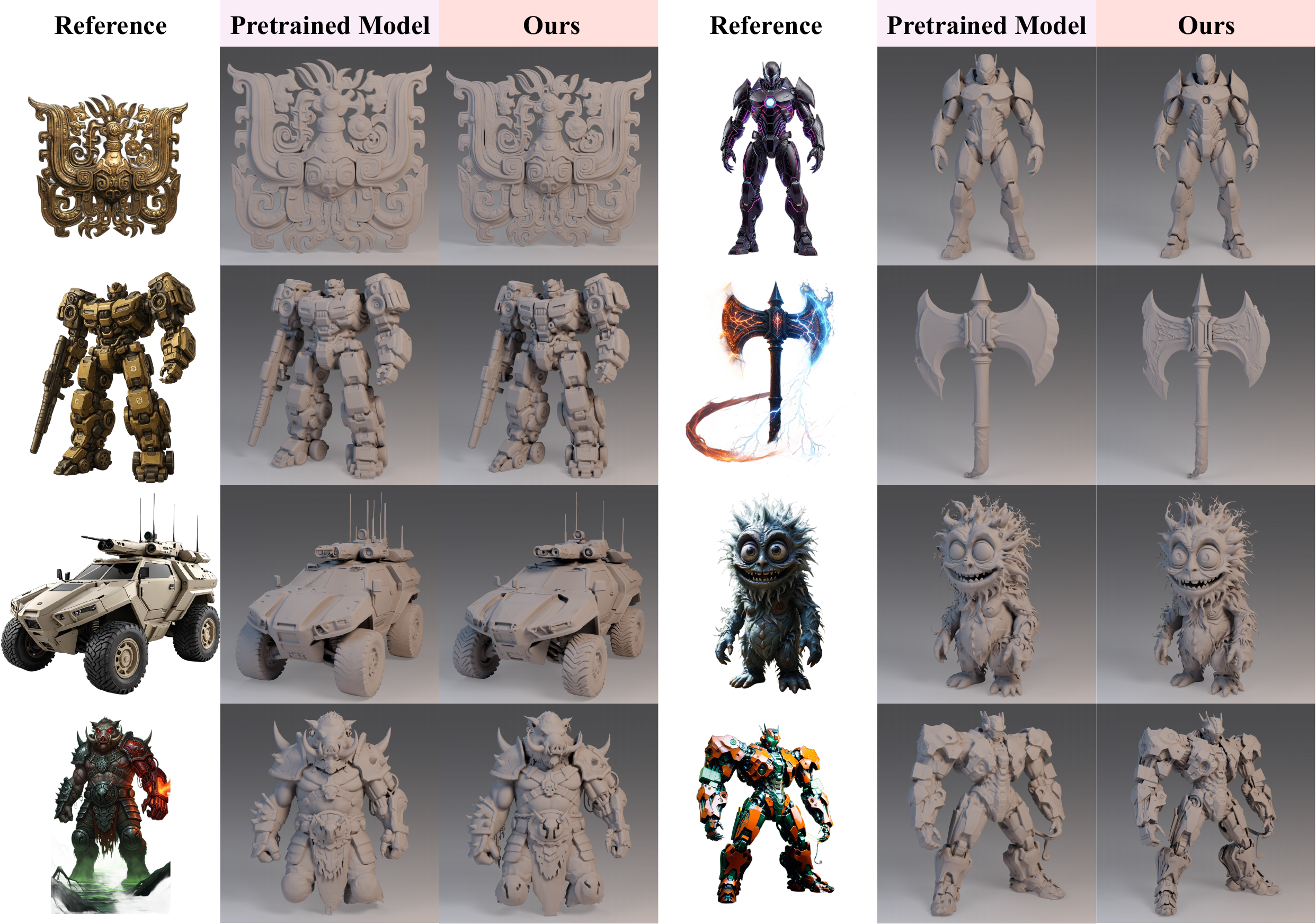}
  \caption{Additional comparisons with the pre-trained model. Each group shows the reference image, the pre-trained output, and our post-trained output.}
  \label{fig:details::qualitative_pretrained}
\end{figure}

\paragraph{Comparison with the Pre-trained Model.}
Figure~\ref{fig:details::qualitative_pretrained} presents additional comparisons between the pre-trained generator and Hybrid3D-RL under the same image conditions. The side-by-side results highlight changes in local geometry and correspondence with the reference image after post-training, complementing the reward and RL-strategy ablations in Section~\ref{sec:exp::ablation}.

\begin{figure}[!t]
  \centering
  \includegraphics[width=\textwidth]{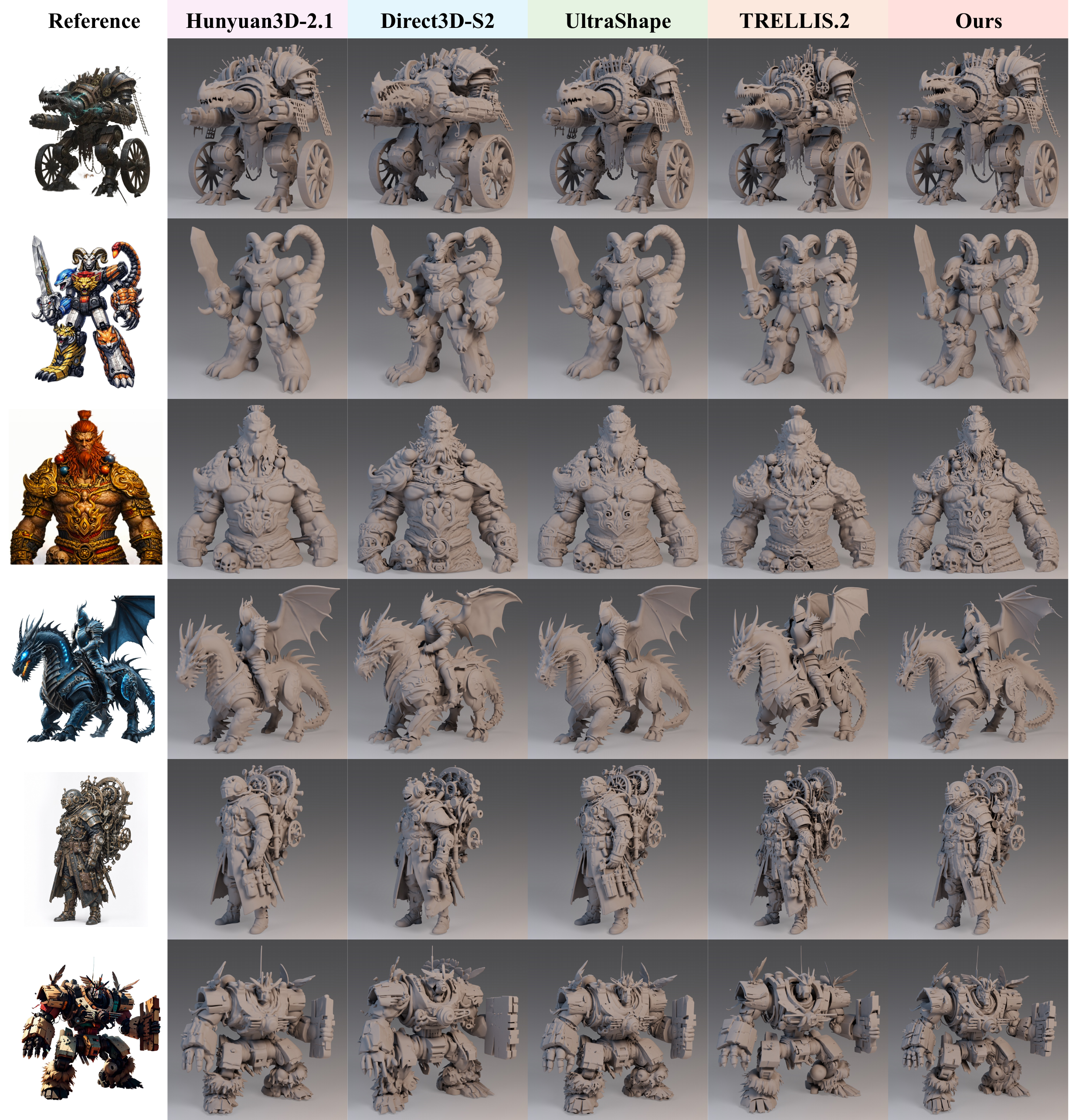}
  \caption{Additional qualitative comparison with recent image-to-3D methods. Hybrid3D-RL produces more complete structures, cleaner surfaces, and finer local geometry across diverse inputs.}
  \label{fig:details::qualitative_comparison}
\end{figure}

\paragraph{Comparison with Other Methods.}
Figure~\ref{fig:details::qualitative_comparison} provides additional comparisons with recent image-to-3D methods. Across diverse object categories, Hybrid3D-RL recovers more complete structures and cleaner local geometry, particularly for thin components and detailed surface regions.

\begin{figure}[!t]
  \centering
  \includegraphics[width=\linewidth]{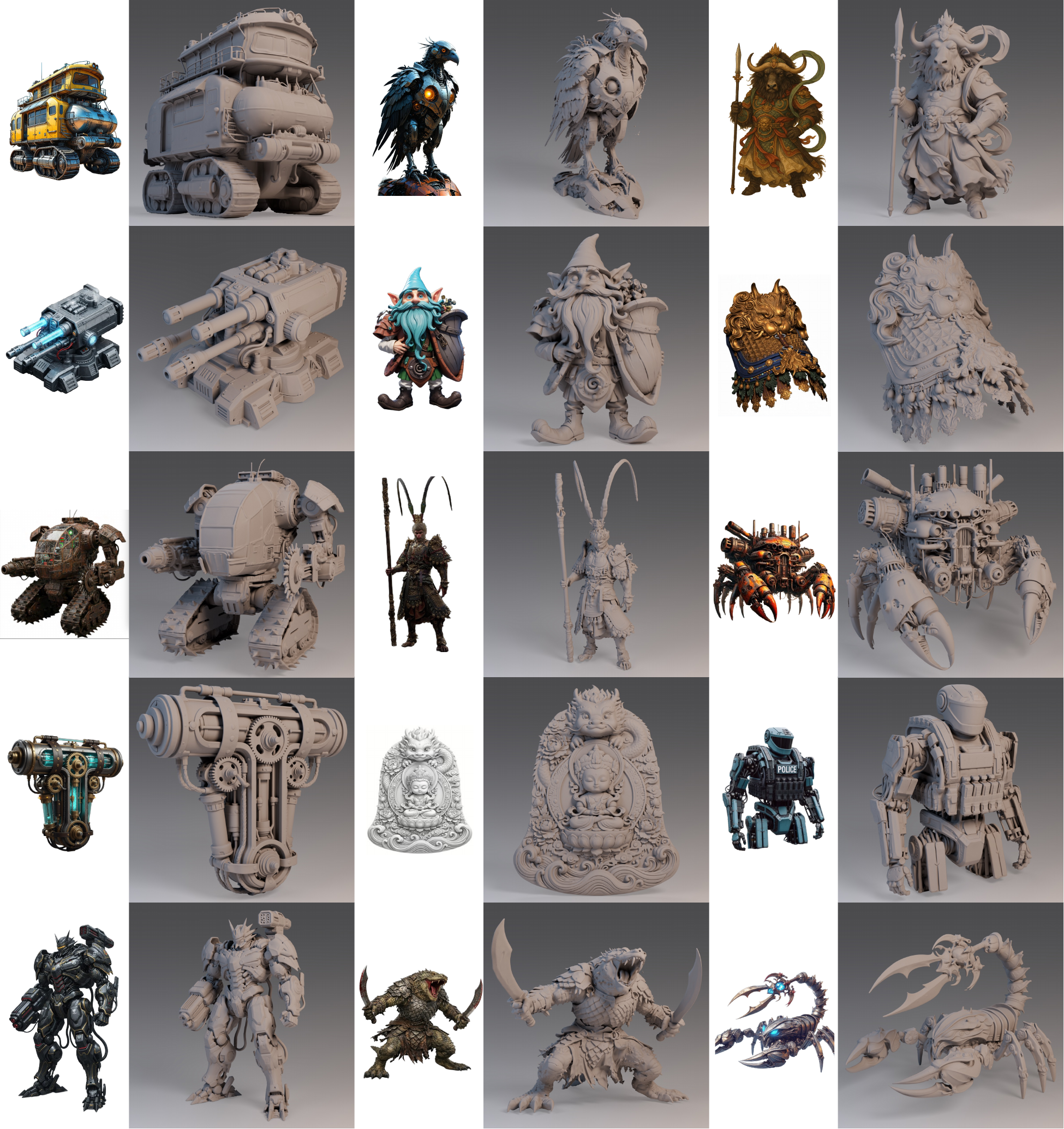}
  \caption{Additional visual results generated by Hybrid3D-RL. Each pair shows the input image (left) and our generated mesh (right).}
  \label{fig:details::more_visual_results}
\end{figure}

\paragraph{Additional Visual Results.}
Figure~\ref{fig:details::more_visual_results} presents additional image-conditioned meshes generated by Hybrid3D-RL, with each input image paired with its corresponding output. These examples cover characters, creatures, and mechanical objects, illustrating the generated geometry for thin structures, layered components, and detailed surface patterns. All generated meshes in this figure are outputs of our model, rather than comparisons with other methods.

\section{Limitations and Future Work}
\label{sec:details::limitations}

Our I-LRM learns a scalar preference from reconstructions produced at different VAE granularities. This supervision captures quality differences associated with reconstruction granularity, but does not disentangle geometric quality from image--geometry consistency. Changes in latent resolution can simultaneously affect the recovered geometry and its correspondence with the conditioning image. Consequently, the learned score does not provide independent control over these two objectives. Different applications may require different trade-offs. For example, asset creation may prioritize detailed, coherent geometry and plausible completion of unseen regions, whereas reference-driven reconstruction may place greater emphasis on fidelity to the observed image. A single entangled preference score cannot directly express these application-specific priorities. Exploring disentangled latent rewards and controllable post-training objectives that separately supervise geometric quality and image--geometry consistency is therefore an important direction for future work.

\section{Conclusion}
\label{sec::conclusion}
We introduced Hybrid3D-RL, a post-training framework for high-fidelity image-conditioned 3D generation. Its I-LRM evaluates geometric quality at the latent level using pre-trained geometric features. Learned from preference pairs constructed through multi-granularity VAE re-encoding, it distinguishes coarse and subtle quality differences without mesh decoding or rendering. HRPO combines this implicit geometric reward with explicit appearance supervision in a hybrid-space formulation. The explicit reward evaluates camera-aligned renderings against the conditioning image, while I-LRM supplies a complementary geometric prior. Together, they promote fine details and image--geometry consistency without prescribing a unique completion of unseen regions. Experiments show that Hybrid3D-RL improves upon the pre-trained generator and outperforms the evaluated methods, producing more detailed meshes with better input-image alignment. These findings demonstrate that combining latent-level quality assessment with image-based supervision offers a practical path toward improving 3D generation beyond pre-training.

\FloatBarrier
\phantomsection
\addcontentsline{toc}{section}{References}
{\small\bibliographystyle{ieeenat_fullname}\bibliography{hybrid3d_rl}}
\end{document}